\documentclass[11pt]{article}
\usepackage[final]{acl}
\usepackage{times}
\usepackage[T1]{fontenc}
\usepackage[utf8]{inputenc}
\usepackage{microtype}
\usepackage{graphicx}
\usepackage{amsmath}
\usepackage{booktabs}
\usepackage{makecell}
\usepackage{colortbl}
\usepackage{url}
\makeatletter
\AddToHook{cmd/@dblfloatplacement/after}{%
  \ifnum\c@page=\getpagerefnumber{fig:vanilla-ce-trajectories}\relax
    \setlength{\@fptop}{0pt}%
    \setlength{\@fpsep}{24pt}%
    \setlength{\@fpbot}{0pt plus 1fil}%
  \fi
}
\makeatother
\title{Direct Mixture Optimization: Your Looped Language Model Is Secretly a Finite Mixture Model}
\author{Ziqi Wei\textsuperscript{1}, Kexin Huang\textsuperscript{1}, Leheng Sheng\textsuperscript{2}, Junkang Wu\textsuperscript{1}, Jiancan Wu\textsuperscript{1}, Xiang Wang\textsuperscript{1} \\
  \textsuperscript{1}University of Science and Technology of China \\
  \textsuperscript{2}National University of Singapore}
\begin{document}
\maketitle
\begin{abstract}
Looped language models offer a natural way to allocate computation across tokens: one token can exit after a few recurrent steps while another continues looping.
A learned exit head implicitly defines a distribution over depths, and each depth provides its own next-token distribution; together, they define the model’s next-token distribution as a finite mixture.
However, the commonly used expected-CE objectives under the exit distribution can be misaligned with this mixture’s negative log-likelihood.
We introduce \emph{Direct Mixture Optimization} (DMO), which directly minimizes this mixture’s negative log-likelihood.
Across models ranging from 80M to 1B parameters, DMO alone improves language-modeling and downstream benchmark performance over expected-CE training with and without exit-distribution entropy regularization.
DMO-trained models also exhibit more adaptive depth allocation and sometimes look ahead: after a correct next-token prediction at exit, additional loops can shift their top prediction to the second future token.
Finally, we accelerate adaptive decoding through asynchronous exact KV cache completion, preserving the sampling distribution.
With exit-depth KV cache reuse, models trained with DMO retain high fidelity to their generations with exact KV caches across both architectures, whereas this robustness is not consistently observed under entropy-regularized expected CE.
\end{abstract}
\begin{figure}[t]
  \centering
  \includegraphics[width=\columnwidth]{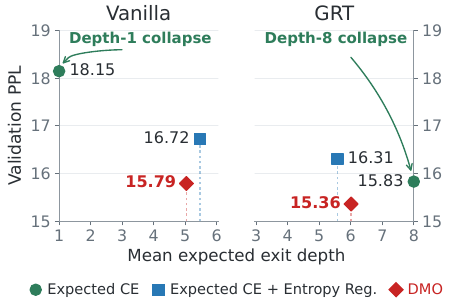}
  \caption{\textbf{DMO alone improves language-modeling performance and avoids exit-depth collapse.}
  On FineWeb-Edu (135M parameters, maximum depth of 8), DMO achieves lower validation PPL
  than expected-CE training with and without exit-distribution entropy regularization
  on both Vanilla and GRT. Unregularized expected CE collapses to depth 1 in Vanilla
  and depth 8 in GRT.}
  \label{fig:dmo-teaser}
\end{figure}
\section{Introduction}

Looped language models repeatedly apply shared Transformer blocks, enabling more computation per token without a proportional increase in parameter count \citep{dehghani2019universal,geiping2025scaling}. Recent frontier models such as Inkling 2 Mini and GLM-5.4 use this additional internal computation to improve reasoning while shortening chains of thought \citep{thinkingmachines2026inkling,zai2026glm54}. However, each additional loop still increases the computational cost per token, making the choice of depth a trade-off between predictive performance and cost. A fixed loop count assigns the same depth to every token, regardless of how much further computation would help its prediction. Adaptive-depth models learn to vary this allocation across tokens, allowing some to exit early while others continue looping \citep{dehghani2019universal,bae2025mixtureofrecursions,zhu2025ouro}.

One way to learn this allocation is through an exit head that predicts a conditional exit probability after each loop \citep{zhu2025ouro}. These conditional probabilities implicitly define an exit distribution over depths. PonderNet \citep{banino2021pondernet} jointly trains predictions and exits by minimizing the expected prediction loss under this distribution and regularizing the exit distribution toward a geometric prior via KL divergence. Ouro \citep{zhu2025ouro} follows this structure in looped language models, combining expected-CE loss with exit-distribution entropy regularization, which is equivalent to KL regularization toward a uniform prior. The entropy regularizer discourages the exit distribution from concentrating at a single depth.

However, this regularization leaves the expected-CE term unchanged. Under stochastic exiting, that term does not directly optimize the model's next-token likelihood. After each loop, the model exits with the predicted conditional probability and samples a token from that depth's vocabulary distribution; otherwise, it continues looping, with exit forced at the maximum depth. This sequential process is in fact equivalent to sampling from a finite mixture defined by the exit distribution and the per depth vocabulary distributions \citep{mclachlan2019finite}. For a context $x$, this mixture is $p(y\,|\,x)=\sum_d\pi_d(x)p_d(y\,|\,x)$, where $\pi_d(x)$ is the exit probability at depth $d$ and $p_d(y\,|\,x)$ is that depth's probability of token $y$. This mixture's negative log-likelihood is $-\log p(y\,|\,x)$, whereas expected-CE loss is $-\sum_d\pi_d(x)\log {p_d(y\,|\,x)}$. We introduce \emph{Direct Mixture Optimization} (DMO), which directly minimizes the mixture's negative log-likelihood through exact marginalization over depth.

Our experiments use both standard Transformer recurrence (Vanilla) and Gated Recurrent Transformers (GRT; \citealp{hegazy2026grt}). We begin with 80M models trained on WikiText-103 \citep{merity2017wikitext} with a maximum depth of 12. Entropy-regularized expected CE yields highly similar late-loop representations and exit distributions that spread over later depths but vary little across sampled tokens. Removing the regularizer instead concentrates exits at the first or final loop, depending on the backbone, whereas DMO improves prediction and learns adaptive depth allocation without it. We then extend the comparison to FineWeb-Edu \citep{penedo2024fineweb}, training 135M models on 11.5B tokens and 1B models on 83.9B tokens. Across the evaluated settings, DMO consistently improves language-modeling and overall downstream performance over expected-CE baselines (Figure~\ref{fig:dmo-teaser}; Table~\ref{tab:main-results}). Beyond these performance gains, we find that DMO-trained models sometimes exhibit lookahead behavior, predicting the second future token in additional loops after exit. Furthermore, we accelerate generation through asynchronous exact KV cache completion and evaluate the efficiency--fidelity trade-off of exit-depth KV cache reuse.

Our contributions are threefold:
\begin{itemize}
  \item \textbf{Objective analysis and performance gains.} We study exact mixture-likelihood training in looped language models with learned exits and provide theoretical analyses of DMO and the expected-CE baselines. Across a series of model scales and two recurrent backbones, DMO improves language-modeling and overall downstream performance over expected-CE training with and without exit-distribution entropy regularization.
  \item \textbf{Adaptive depth allocation and lookahead behavior.} We show that DMO enables more adaptive depth allocation without any exit-distribution regularization. We further find that models trained with DMO sometimes look ahead: after correctly predicting the next token at exit, their top prediction can shift to the second future token through additional loops, while models trained with entropy-regularized expected CE exhibit near-zero second-future-token accuracy.
  \item \textbf{Practical adaptive generation.} We enable faster decoding by overlapping subsequent token generation with exact KV cache completion, preserving the model’s sampling distribution. With exit-depth KV cache reuse, models trained with DMO retain high fidelity to their generations with exact KV caches across both architectures, whereas this robustness is not consistently observed under entropy-regularized expected CE.
\end{itemize}

\section{Revisiting the Training Objective for Adaptive Depth}
\label{sec:revisiting-objective}

\begin{figure*}[t]
  \centering
  \includegraphics[width=\textwidth]{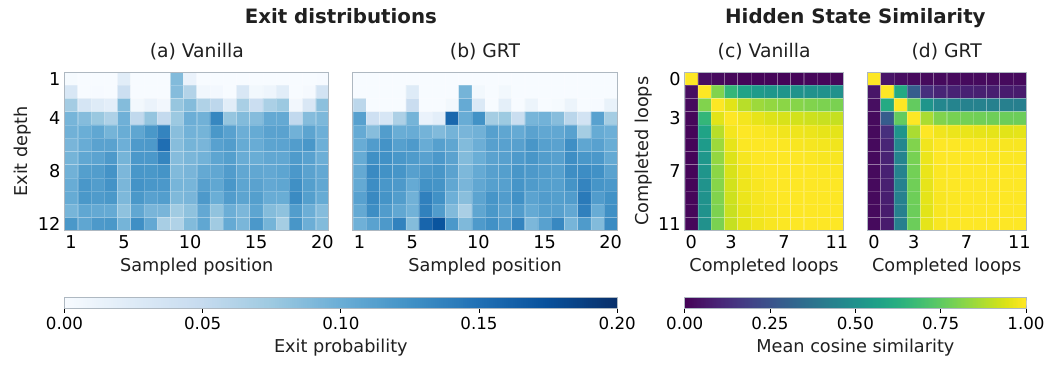}
  \caption{\textbf{Exit distributions vary little across sampled positions, while late-loop hidden states are highly similar.}
  We examine 80M Vanilla and GRT models trained on WikiText-103 with entropy-regularized expected CE and a maximum depth of 12.
  \textbf{(a,b)} Exit distributions at the same 20 sampled validation positions, with probability spread over later depths.
  \textbf{(c,d)} Pairwise cosine similarities between hidden states across completed loops, computed per position and averaged over 2,048 validation positions.
  Completed loops 0 denotes the initial token embedding.}
  \label{fig:objective-diagnostics}
\end{figure*}

We begin by examining the entropy-regularized expected-CE objective used for joint training in Ouro \citep{zhu2025ouro}. For a context $x$ and target token $y$, let $\pi_d(x)$ denote the probability of exiting at depth $d$, and $p_d(y\,|\,x)$ the corresponding next-token probability. With a maximum depth $D$, the objective is:
\begin{equation}
  \begin{split}
    \mathcal L_{\mathrm{Ouro}}(x,y)
    &= -\sum_{d=1}^{D}\pi_d(x)\log p_d(y\,|\,x) \\
    &\quad -\beta H(\pi(x)),
  \end{split}
  \label{eq:entropy-regularized-ce}
\end{equation}
where $H(\pi)=-\sum_d\pi_d\log\pi_d$. The expected-CE term jointly trains the per-depth predictions and exit head, while the entropy term discourages the exit distribution from concentrating at a single depth. Setting $\beta=0$ yields the unregularized expected-CE ablation.

We inspect this objective using 80M Vanilla and GRT models trained on WikiText-103 with a maximum depth of 12. Vanilla directly iterates the Transformer stack, whereas GRT uses the input embedding as a fixed anchor and combines each candidate update with the previous state through an elementwise gate (Appendix~\ref{app:training-details}). Figure~\ref{fig:objective-diagnostics}(a,b) shows their exit distributions at the same 20 sampled validation positions. Both models place little probability on early exits and spread most of their mass over later depths, with broadly similar distribution shapes across the sampled positions. This pattern is consistent with the two terms of the objective: expected CE can suppress poorly predictive early exits, while entropy regularization encourages the remaining probability mass to spread across later depths. The less expected observation is that \textbf{late-loop hidden states are highly similar} (Figure~\ref{fig:objective-diagnostics}(c,d)). These observations echo findings in Ouro-style models \citep{mishra2026enabling} and raise the question of whether the model is learning to use additional loops to produce more useful predictions for different inputs. This question is particularly relevant during joint training: Ouro's subsequent stage freezes the language model and tunes only the exit head, which can reallocate probability among existing per-depth predictions but cannot relearn those predictions.

We therefore remove the entropy regularizer while retaining expected CE to test whether this yields more adaptive depth allocation and better predictions. We observe \textbf{gate collapse} \citep{song2026adaponderlm} toward opposite boundaries: the mean expected exit depth falls from 7.62 to 1.00 in Vanilla and rises from 8.08 to 11.99 in GRT. Validation PPL worsens for Vanilla but improves for GRT. Removing entropy regularization therefore neither yields adaptive depth allocation nor consistently improves prediction. These results shift our attention to the expected-CE term shared by both objectives, specifically whether it directly optimizes the likelihood induced by sequential exiting.

\section{Direct Mixture Optimization}
\label{sec:dmo}

\subsection{Exact Mixture-Likelihood Training}
\label{sec:dmo-likelihood}

To identify the likelihood induced by sequential exiting, let $\lambda_d(x)$ denote the conditional probability of exiting after loop $d$, given that no earlier exit has occurred. We set $\lambda_D(x)=1$ to force exit at the maximum depth. The resulting exit distribution is:
\begin{equation}
  \pi_d(x)=\lambda_d(x)\prod_{j<d}\bigl(1-\lambda_j(x)\bigr).
  \label{eq:exit-distribution}
\end{equation}
Exiting sequentially according to these probabilities and sampling a token from the exit depth's vocabulary distribution induces a finite mixture \citep{mclachlan2019finite}. DMO directly minimizes its negative log-likelihood:
\begin{equation}
  \begin{gathered}
    p(y\,|\,x)=\sum_{d=1}^{D}\pi_d(x)p_d(y\,|\,x),\\
    \mathcal L_{\mathrm{DMO}}(x,y)=-\log p(y\,|\,x).
  \end{gathered}
  \label{eq:dmo-objective}
\end{equation}
The next-token distribution in Eq.~\eqref{eq:dmo-objective} takes the classical mixture-of-experts form \mbox{\citep{jacobs1991adaptive}}, where each depth defines an expert $p_d$ whose gating weight is the exit probability $\pi_d(x)$. These experts share parameters and predict from successive recurrent states. With a shared softmax head, this yields a mixture of softmaxes \citep{yang2018breaking} over recurrent depths (Figure~\ref{fig:mixture-comparison}).

Since the exit distribution has finite support, we marginalize over depth exactly using log-sum-exp. We average $\mathcal L_{\mathrm{DMO}}$ over valid prediction positions and jointly train the backbone and exit head without any exit-distribution regularization.

\subsection{Relation to Expected-CE Objectives}
\label{sec:dmo-objective-relation}

For an observed target token $y$, define the posterior responsibility of depth $d$ as:
\begin{equation}
  r_d(x,y)=\frac{\pi_d(x)p_d(y\,|\,x)}{\sum_{j=1}^{D}\pi_j(x)p_j(y\,|\,x)}.
  \label{eq:posterior-responsibility}
\end{equation}
With \mbox{$\ell_d=-\log p_d(y\,|\,x)$}, expected CE decomposes as:
\begin{equation}
  \begin{aligned}
    \mathcal L_{\mathrm{Exp\text{-}CE}}
    &=\sum_d\pi_d\ell_d\\
    &=\mathcal L_{\mathrm{DMO}}+\mathrm{KL}(\pi\|r).
  \end{aligned}
  \label{eq:objective-decomposition}
\end{equation}
Thus, expected CE additionally penalizes disagreement between exit probabilities and posterior responsibilities. However, this penalty admits shortcuts through redundant predictions across depths or collapse to a single exit depth: With entropy regularization keeping exits diffuse, the penalty favors similar target-token probabilities across depths, helping explain the late-loop similarity observed in Section~\ref{sec:revisiting-objective}. Without entropy regularization, the penalty instead favors concentration at a single depth, where $\pi=r$ eliminates it, helping explain the gate collapse observed in Section~\ref{sec:revisiting-objective}. DMO directly optimizes the mixture likelihood without this additional penalty.

\subsection{Training Signals Across Depths}
\label{sec:dmo-training-signals}

The objective difference also changes how prediction supervision is allocated. Holding the exit probabilities fixed, the derivatives with respect to the per-depth losses are:
\begin{equation}
  \frac{\partial\mathcal L_{\mathrm{Ouro}}}{\partial\ell_d}=\pi_d,
  \qquad
  \frac{\partial\mathcal L_{\mathrm{DMO}}}{\partial\ell_d}=r_d.
  \label{eq:prediction-weights}
\end{equation}
The entropy term does not affect the derivative with respect to $\ell_d$ because it depends only on the exit distribution. Under expected CE, the gradient of each per-depth loss is weighted by the corresponding exit probability. Under DMO, that weight additionally reflects its probability assigned to the correct token: $r_d/\pi_d=p_d(y\,|\,x)/p(y\,|\,x)$. Depths that predict the target better than the mixture receive increased relative weight, while those assigning little probability to it receive less.

These weights describe how prediction supervision is allocated across depths; joint training also propagates gradients through the exit distribution. Appendix~\ref{app:objective-analysis} provides a complete gradient comparison, surrogate objectives, and a variational interpretation of the objective relationship.

\section{Experiments}
\label{sec:experiments}

\begin{table*}[t]
  \centering
  \small
  \newcommand{\scorestd}[2]{#1{\scriptsize\(\,\pm\,#2\)}}
  \setlength{\tabcolsep}{3pt}
  \begin{tabular*}{\textwidth}{@{\extracolsep{\fill}}llrrrrrr@{}}
    \toprule
    \makecell[l]{Model} & \makecell[l]{Training method}
      & \multicolumn{1}{c}{\makecell{Val. PPL $\downarrow$}}
      & \multicolumn{1}{c}{\makecell{WikiText-103\\PPL $\downarrow$}}
      & \multicolumn{1}{c}{\makecell{LAMBADA\\PPL $\downarrow$}}
      & \multicolumn{1}{c}{\makecell{CORE $\uparrow$}}
      & \multicolumn{1}{c}{\makecell{CORE-\\Extended $\uparrow$}}
      & \multicolumn{1}{c@{}}{\makecell{Depth}} \\
    \midrule
    Vanilla 135M & Expected CE + Entropy Reg. & 16.72 & 42.09 & 68.49 & \scorestd{15.35}{0.33} & \scorestd{9.67}{0.34} & 5.47 \\
            & Expected CE               & 18.15 & 48.15 & 83.61 & \scorestd{13.16}{0.22} & \scorestd{7.76}{0.22} & 1.00 \\
            & DMO + Entropy Reg.        & 15.95 & 38.04 & 40.70 & \scorestd{17.39}{0.15} & \scorestd{10.33}{0.34} & 4.88 \\
            & DMO                       & \textbf{15.79} & \textbf{37.57} & \textbf{31.59} & \scorestd{\textbf{18.16}}{0.25} & \scorestd{\textbf{11.32}}{0.25} & 5.04 \\
    \midrule
    GRT 135M & Expected CE + Entropy Reg. & 16.31 & 42.24 & 55.95 & \scorestd{16.13}{0.16} & \scorestd{10.07}{0.17} & 5.58 \\
            & Expected CE               & 15.83 & 39.97 & 44.96 & \scorestd{17.79}{0.13} & \scorestd{\textbf{11.22}}{0.27} & 8.00 \\
            & Uniform sampling$\dagger$ & 16.60 & 40.79 & 66.47 & \scorestd{15.27}{0.08} & \scorestd{9.91}{0.08} & 15.00 \\
            & DMO                       & \textbf{15.36} & \textbf{35.67} & \textbf{33.29} & \scorestd{\textbf{18.53}}{0.22} & \scorestd{\textbf{11.22}}{0.20} & 6.01 \\
    \midrule
    Vanilla 1B & Expected CE + Entropy Reg. & 9.48 & 23.10 & 12.06 & \scorestd{32.54}{0.03} & \scorestd{19.62}{0.65} & 5.33 \\
               & DMO & \textbf{9.18} & \textbf{20.68} & \textbf{8.77} & \scorestd{\textbf{35.71}}{0.09} & \scorestd{\textbf{22.14}}{0.44} & 5.41 \\
    \bottomrule
  \end{tabular*}
  \caption{Language-modeling and downstream results for models trained on FineWeb-Edu. CORE and CORE-Extended scores are multiplied by 100 and reported as mean $\pm$ standard deviation over three evaluation seeds. Learned-exit models use maximum depth 8; Depth denotes mean expected exit depth on FineWeb-Edu validation. $\dagger$Uniform sampling uses a depth drawn uniformly from 1--15 per training step and the final-depth prediction at depth 15 for evaluation. Bold indicates the best quality result within each backbone and scale.}
  \label{tab:main-results}
\end{table*}

\subsection{Experimental Setup}
\label{sec:experimental-setup}

We train 80M-parameter models on 1.5B tokens from WikiText-103 \citep{merity2017wikitext} and use FineWeb-Edu \citep{penedo2024fineweb} for the two larger scales: 11.5B tokens for 135M-parameter models and 83.9B tokens for 1B-parameter models. The maximum recurrent depth is 12 for the 80M models and 8 for the 135M and 1B models. We compare DMO and the expected-CE baselines on Vanilla and GRT under matched training conditions. Table~\ref{tab:main-results} additionally includes entropy-regularized DMO for Vanilla and uniform-depth training for GRT. Full training details are provided in Appendix~\ref{app:training-details}.

We report validation PPL at all three scales and additionally evaluate the 135M and 1B models on WikiText-103, LAMBADA \citep{paperno2016lambada}, and the CORE and CORE-Extended benchmarks \citep{li2024datacomp}. Evaluation details are provided in Appendix~\ref{app:evaluation-protocol}.

\subsection{Main Results}
\label{sec:main-results}

In the 80M WikiText-103 setting examined in Section~\ref{sec:revisiting-objective}, DMO alone improves validation PPL over both expected-CE baselines. It also avoids the boundary-depth collapse observed with unregularized expected CE. Full results are provided in Appendix~\ref{app:wikitext80m-results}.

In the larger FineWeb-Edu settings, DMO achieves the best overall language-modeling and downstream performance (\mbox{Table~\ref{tab:main-results}}). For example, relative to entropy-regularized expected CE, it reduces validation PPL at 135M parameters by 5.6\% for Vanilla and 5.8\% for GRT, and improves CORE by 9.7\% and CORE-Extended by 12.8\% for the 1B Vanilla model. Moreover, adding entropy regularization to DMO brings no further gains on 135M Vanilla, suggesting that DMO alone is sufficient to learn accurate predictions and adaptive exits. Beyond the expected-CE baselines, DMO also outperforms GRT's original uniform depth-sampling recipe at matched expected training depth.

\section{What Do Different Recurrent Depths Learn?}
\label{sec:depth-behavior}

Beyond these performance gains, we examine how DMO allocates recurrent depth and how its predictions evolve across loops. We compare the 135M models trained with DMO and entropy-regularized expected CE.

\subsection{Input-Dependent Depth Allocation}
\label{sec:depth-allocation}

We first quantify variation across 409,600 FineWeb-Edu validation positions shared by all four models, using the mean KL divergence from individual exit distributions to their overall mean. DMO yields substantially greater variation than entropy-regularized expected CE: 0.48 versus 0.05 nats on Vanilla and 0.31 versus 0.05 nats on GRT. This measure equals the mutual information between input context and exit depth, a measure of their statistical dependence. Interestingly, the per-token entropy regularizer in Ouro's training objective actually penalizes this dependence (Appendix~\ref{app:exit-mi}).

To examine whether this variation reflects where predictions are most accurate, we group these same positions by each model's oracle depth, $d^*(x,y)=\arg\max_d p_d(y\,|\,x)$, and average their exit distributions within each group.

\begin{figure}[t]
  \centering
  \includegraphics[width=\columnwidth]{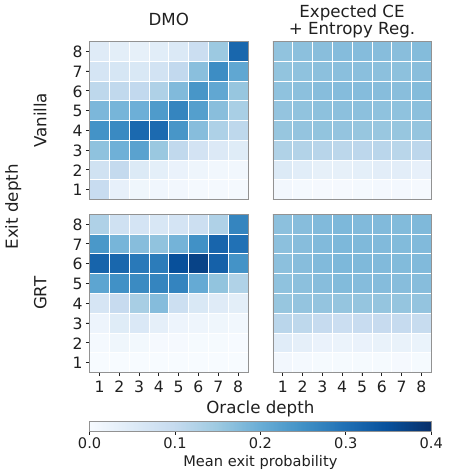}
  \caption{Exit distributions conditioned on oracle depth for the 135M models. Each heatmap column averages exit probabilities over positions with the same oracle depth. All models use the same 409,600 FineWeb-Edu validation positions.}
  \label{fig:oracle-depth-exits}
\end{figure}

\begin{figure*}[t]
  \centering
  \includegraphics[width=\textwidth]{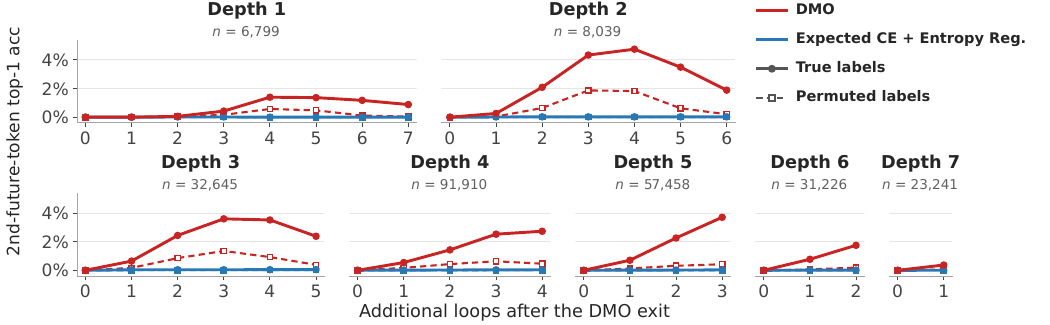}
  \caption{Post-exit lookahead in Vanilla 135M models on positions from 1,024 FineWeb-Edu validation documents. We select positions where the next two tokens differ and both models correctly predict the next token at DMO's most probable exit depth. Solid lines report second-future-token accuracy; dashed lines average 64 matched cross-document permutations. Each panel uses the same $n$ positions for both models at every depth.}
  \label{fig:post-exit-lookahead}
\end{figure*}

Figure~\ref{fig:oracle-depth-exits} shows that entropy-regularized expected CE yields similar exit distributions across oracle depths on both backbones. In contrast, under DMO, Vanilla allocates more probability to later exits as the oracle depth increases. GRT retains a preference for middle-to-late depths, but also shifts probability toward deeper exits for larger oracle depths. These results suggest that DMO's learned exits better reflect where predictions are most accurate. To further examine whether this alignment translates into better predictions, we conduct two ablations and find that DMO benefits substantially from adapting exit probabilities to individual inputs, whereas entropy-regularized expected CE benefits only marginally (Appendix~\ref{app:exit-ablations}).

\subsection{Post-exit Lookahead}
\label{sec:post-exit-lookahead}

Per-position CE trajectories provide a complementary view: under DMO, the loss on the next token can sometimes decrease and then rise with further loops (Appendix~\ref{app:prediction-trajectories}). We therefore inspect what the model predicts at later depths and find that its top prediction sometimes shifts from the next token to the second future token. Appendix~\ref{app:lookahead-examples} illustrates this shift with one example from each backbone.

To quantify this behavior, we group positions by DMO's most probable exit depth $e=\arg\max_d\pi_d(x)$. We compare the models at shared positions where $e<8$, the next two tokens $y_1$ and $y_2$ differ, and both models correctly predict $y_1$ at depth $e$. Continuing at the same position without feeding $y_1$, we measure top-1 accuracy on $y_2$. To control for common continuations of $y_1$, we permute $y_2$ across documents within each $(e,y_1)$ group, using the same positions and permutations for both models.

Figure~\ref{fig:post-exit-lookahead} shows that DMO's second-future-token accuracy in Vanilla rises above its matched permutation control across all seven exit-depth groups, while the entropy-regularized expected-CE baseline remains near zero. Moreover, pooled across all seven exit-depth groups, DMO's accuracy at the final loop is 7.1 times that of its matched permutation control. We observe the same pattern in GRT (Appendix~\ref{app:grt-lookahead}). Together, these results suggest that DMO supports context-dependent post-exit lookahead, a behavior less pronounced under entropy-regularized expected CE. Appendix~\ref{app:lookahead-objective-properties} offers a possible explanation based on how DMO and expected CE constrain predictions at later depths.

\section{Adaptive Text Generation}
\label{sec:adaptive-generation}
\setcounter{dbltopnumber}{1}

We next examine how DMO's learned exits translate into efficient text generation. We first enable earlier token emission through asynchronous exact KV cache completion, preserving the model's sampling distribution. We then compare DMO and entropy-regularized expected CE when exit-depth KV cache reuse skips the remaining computation, focusing on efficiency and fidelity to generation with exact KV caches.

\begin{figure*}[t]
  \centering
  \includegraphics[width=15cm]{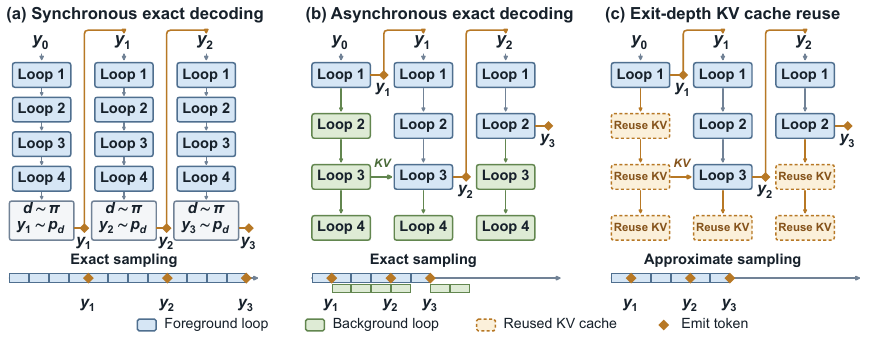}
  \caption{Generation strategies with four loops and illustrative exit depths 1, 3, and 2. \textbf{(a)} Synchronous decoding emits after all loops. \textbf{(b)} Asynchronous completion overlaps remaining loops with subsequent generation. \textbf{(c)} KV cache reuse skips those loops. Horizontal KV arrows illustrate historical dependencies. Timelines assume equal loop durations and negligible sampling costs.}
  \label{fig:adaptive-generation-mechanism}
\end{figure*}

\subsection{Asynchronous Exact Decoding}
\label{sec:async-exact-kv}

Later tokens may require historical KV entries at depths beyond an earlier token's exit. Ouro's released implementation supplies these entries by completing all recurrent steps before selecting an exit prediction \citep{zhu2025ouro}. We use this execution pattern as the synchronous exact decoding protocol (Figure~\ref{fig:adaptive-generation-mechanism}a), sampling a depth from $\pi$ and then a token from $p_d$ with a single vocabulary projection. This samples exactly from the mixture distribution in Equation~\ref{eq:dmo-objective}.

Our asynchronous protocol instead samples exits online using $\lambda_d$ and emits a token from $p_d$ immediately upon exit. Each background worker handles one recurrent depth, processing unfinished tokens in position order as soon as their dependencies are ready. Meanwhile, generation proceeds to the next token, which waits only when the historical KV entries required at its current depth are unavailable (Figure~\ref{fig:adaptive-generation-mechanism}b). This preserves the mixture sampling distribution while overlapping computation across tokens.

Both protocols complete all loops; the latency benefit comes from this overlap. Table~\ref{tab:decoding-efficiency} shows that asynchronous decoding reduces latency for all four models relative to synchronous decoding.

\subsection{Fidelity under KV Cache Reuse}
\label{sec:kv-reuse}

We next examine how skipping post-exit computation affects generation fidelity. Following prior work \citep{geiping2025scaling,song2026adaponderlm,mishra2026enabling}, we reuse the exit depth's KV entries at the corresponding Transformer layers in deeper loops, reducing computation and KV memory usage (Figure~\ref{fig:adaptive-generation-mechanism}c). \citet{prairie2026benice} show that robustness to KV-sharing varies across models and training setups. We therefore compare models trained with DMO and entropy-regularized expected CE under the same reuse strategy, measuring fidelity to each model's generations with exact KV caches.

We evaluate the four 135M models using 5,000 shared FineWeb-Edu prompts, each with a 64-token prefix and up to 512 continuation tokens. We measure fidelity using MAUVE \citep{pillutla2021mauve} between each model's generations with exact and reused KV caches. Details of the generation settings and MAUVE computation are described in Appendices~\ref{app:generation-setup} and~\ref{app:mauve-computation}.

\begin{table*}[t]
  \centering
  \begingroup
  \newsavebox{\decodingefficiencytable}
  \sbox{\decodingefficiencytable}{%
  \fontsize{9.5}{11}\selectfont%
  \newcommand{\speeddepth}[2]{#1$\times$\,{\scriptsize(#2)}}%
  \setlength{\tabcolsep}{2pt}%
\setlength{\aboverulesep}{1.5pt}\setlength{\belowrulesep}{2pt}%
  \renewcommand{\arraystretch}{0.90}%
  \begin{tabular}{@{}llcccc@{}}
    \toprule
    & & \multicolumn{1}{c}{Asynchronous exact}
        & \multicolumn{3}{c}{Exit-depth KV cache reuse} \\
    \cmidrule(lr){3-3}\cmidrule(l){4-6}
    Backbone & Objective
      & \multicolumn{1}{c}{Speedup $\uparrow$}
      & \multicolumn{1}{c}{Speedup $\uparrow$}
      & \multicolumn{1}{c}{FLOPs saved $\uparrow$}
      & \multicolumn{1}{c@{}}{Memory saved $\uparrow$} \\
    \midrule
    Vanilla & DMO
      & \speeddepth{1.35}{5.06}
      & \speeddepth{1.41}{5.35} & 27.5\% & 28.8\% \\
      & Expected CE + Entropy Reg.
      & \speeddepth{1.28}{5.51}
      & \speeddepth{1.35}{5.64} & 24.0\% & 25.6\% \\
    \midrule
    GRT & DMO
      & \speeddepth{1.20}{6.04}
      & \speeddepth{1.24}{6.20} & 16.1\% & 19.6\% \\
      & Expected CE + Entropy Reg.
      & \speeddepth{1.26}{5.65}
      & \speeddepth{1.30}{5.87} & 22.3\% & 23.1\% \\
    \bottomrule
  \end{tabular}%
  }
  \usebox{\decodingefficiencytable}
  \captionsetup{width=\wd\decodingefficiencytable}
  \caption{Efficiency gains for 135M models on FineWeb-Edu validation prompts with 64-token prefixes and up to 512 generated tokens, relative to synchronous exact decoding of the same model. Parentheses give mean sampled exit depths. FLOPs and KV memory savings include prefill. Measurement details and absolute costs are provided in Appendix~\ref{app:efficiency-measurements}.}
  \label{tab:decoding-efficiency}
  \endgroup
\end{table*}

\begin{figure}[!htbp]
  \centering
  \includegraphics[width=7.7cm]{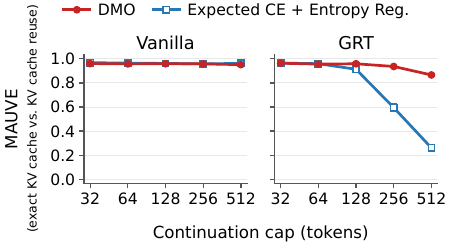}
  \caption{MAUVE between each model's generations with exact and reused KV caches. Points show mean $\pm$ std over three generation seeds. Most error bars are smaller than the markers. Shorter caps truncate the same saved continuations.}
  \label{fig:kv-reuse-mauve}
\end{figure}

KV cache reuse reduces computation and KV memory usage for all four models (Table~\ref{tab:decoding-efficiency}), but its effects on generation fidelity differ across objectives and backbones (Figure~\ref{fig:kv-reuse-mauve}). On Vanilla, models trained with either objective maintain similarly high fidelity across continuation lengths. On GRT, however, DMO yields substantially higher fidelity than entropy-regularized expected CE on long continuations: MAUVE at the 512-token cap is 0.866 versus 0.261. Models trained with DMO thus retain high generation fidelity under KV cache reuse on both backbones, whereas this robustness is not consistently observed under entropy-regularized expected CE.

\setlength{\textfloatsep}{12pt plus 2pt minus 2pt}

\section{Related Work}
\label{sec:related-work}

\paragraph{Learning adaptive depth.}
PonderNet \citep{banino2021pondernet} and Ouro \citep{zhu2025ouro} jointly train predictions and exits using expected prediction loss with regularization of individual exit distributions. \citet{popescu2026adaptivedepth} study how coupling exit decisions with per-depth supervision under expected CE shapes representations and learned exit behavior. \citet{mishra2026enabling} instead regularize the batch-averaged exit distribution toward a prior, allowing greater variation across tokens while retaining expected CE. We independently explored this approach and tested several priors and divergence penalties. However, after developing DMO, we found that it achieves lower validation PPL than all these configurations on both backbones without requiring any human prior (Appendix~\ref{app:wikitext80m-results}).

\paragraph{Mixture-likelihood training.}
N-vium \citep{lorenc2026nvium} trains a mixture of next-token distributions from different depths in a standard Transformer with a regularized mixture-likelihood objective. However, mixture-likelihood training alone does not guarantee adaptive exits: N-vium reports collapse to a single depth without exit regularization and uses an initial balancing phase. In our experiments, models trained with DMO alone do not exhibit this collapse. We hypothesize that parameter sharing across loops itself acts as an implicit regularizer \citep[Section~7.9]{goodfellow2016deep} against exit collapse, as training focused on one exit still updates parameters shared across all depths. Final-Loop Mixtures \citep{williams2026finalloop} apply mixture-likelihood training to parallel branches in the final loop. TaH2 \citep{you2026tah2} converts a pretrained non-looped model into an adaptive looped model through post-training with a mixture-likelihood loss and \mbox{auxiliary exit supervision}. We instead isolate and analyze the effects of mixture-likelihood versus expected-CE training when pre-training looped language models from scratch. Across both recurrent backbones, DMO improves prediction and learns adaptive exits without any exit regularization or \mbox{auxiliary exit supervision}.

\paragraph{Prediction behavior across loops.}
LoopMTP \citep{shomali2026loopmtp} explicitly aligns hidden states at successive loops with future-token embeddings. Floodgates \citep{suleymanzade2026floodgates} adapts shallow loops to predict multiple future tokens in parallel for speculative decoding. Our observations complement these approaches: with next-token supervision alone, models trained with DMO sometimes shift their top prediction from the correct next token at exit to the second future token through additional loops, using the original vocabulary head without extending the input.

\paragraph{Robustness to KV sharing.}
Reusing exit-depth KV caches allows looped language models to skip remaining loops and reduce computation and KV memory usage \citep{geiping2025scaling,song2026adaponderlm,mishra2026enabling}. However, \citet{prairie2026benice} show that robustness to KV-sharing varies across models and training setups. We find that models trained with DMO retain high generation fidelity under KV-sharing across both architectures, whereas this robustness is not consistently observed under entropy-regularized \mbox{expected CE}.

\section{Conclusion}
\label{sec:conclusion}

\begingroup
\setlength{\parfillskip}{0.25\linewidth plus 1fil}
We studied looped language models with learned exits as finite mixture models and introduced DMO to optimize the likelihood induced by stochastic exiting. Our analysis identifies an additional KL penalty in expected-CE objectives and shows how DMO and these objectives allocate prediction supervision differently across depths. Across a series of model scales and two recurrent backbones, DMO improves predictive performance and learns adaptive exits without exit regularization. Beyond these gains, models trained with DMO exhibit context-dependent post-exit lookahead and retain high generation fidelity under exit-depth KV cache reuse on both backbones. Together, these findings show that the prediction objective shapes how recurrent computation is allocated, what later loops predict, and how faithfully models generate when post-exit computation is skipped. DMO provides a principled basis for learning adaptive depth by optimizing the predictive distribution that \mbox{the exit mechanism defines.}
\par\endgroup
\setlength{\textfloatsep}{20pt plus 2pt minus 4pt}
\section*{Limitations}

Our experiments cover 80M- and 135M-parameter models on two recurrent backbones, with additional 1B-scale experiments on Vanilla. Generation fidelity under KV cache reuse is evaluated with 64-token prefixes and continuations of up to 512 tokens. The extent to which these results generalize to larger models, other architectures, and longer contexts and continuations remains to be established.

Our analysis of lookahead behavior focuses on second-future-token prediction at positions where both compared models correctly predict the next token at DMO's most probable exit depth. These findings provide evidence of context-dependent lookahead, but whether this behavior can support effective multi-token generation remains an open question.

\bibliography{references}
\clearpage

\setcounter{dbltopnumber}{2}
\appendix
\numberwithin{equation}{section}
\section{Objective and Gradient Analyses}
\label{app:objective-analysis}

We first compare the gradients and equivalent surrogate objectives of expected CE and DMO, then analyze Ouro's full entropy-regularized objective within a common variational framework. We use the notation of Section~\ref{sec:dmo}. All derivatives are taken at a fixed context--target pair $(x,y)$ with respect to the joint backbone and exit-head parameters $\theta$.

\subsection{Complete Gradient Comparison}
\label{app:gradients}

\paragraph{Expected-CE gradient.}
Let $\bar\ell=\sum_d\pi_d\ell_d$ be the expected loss. We apply the product rule, use $\nabla_\theta\pi_d=\pi_d\nabla_\theta\log\pi_d$, and center the exit term:
\begin{equation}
  \begin{aligned}
    &\nabla_\theta\mathcal L_{\mathrm{Exp\text{-}CE}}\\
    &=\nabla_\theta\sum_d\pi_d\ell_d\\
    &=\sum_d\bigl(\pi_d\nabla_\theta\ell_d
      +\ell_d\nabla_\theta\pi_d\bigr)\\
    &=\sum_d\pi_d\nabla_\theta\ell_d
      +\sum_d\pi_d\ell_d\nabla_\theta\log\pi_d\\
    &=\sum_d\pi_d\nabla_\theta\ell_d
      +\sum_d\pi_d(\ell_d-\bar\ell)\nabla_\theta\log\pi_d.
  \end{aligned}
  \label{eq:app-ce-gradient}
\end{equation}

\paragraph{DMO gradient.}
Differentiating the mixture negative log-likelihood gives:
\begin{equation}
  \begin{aligned}
    &\nabla_\theta\mathcal L_{\mathrm{DMO}}\\
    &=-\nabla_\theta\log\sum_d\pi_dp_d(y\,|\,x)\\
    &=-\frac{1}{p(y\,|\,x)}
      \nabla_\theta\sum_d\pi_dp_d(y\,|\,x)\\
    &=-\sum_d\frac{\nabla_\theta[\pi_dp_d(y\,|\,x)]}
      {p(y\,|\,x)}\\
    &=-\sum_d\frac{\pi_dp_d(y\,|\,x)}{p(y\,|\,x)}
      \nabla_\theta\log[\pi_dp_d(y\,|\,x)]\\
    &=-\sum_dr_d\nabla_\theta\log[\pi_dp_d(y\,|\,x)]\\
    &=-\sum_dr_d\bigl(\nabla_\theta\log\pi_d
      +\nabla_\theta\log p_d(y\,|\,x)\bigr)\\
    &=\sum_dr_d\nabla_\theta\ell_d
      -\sum_dr_d\nabla_\theta\log\pi_d.
  \end{aligned}
  \label{eq:app-dmo-gradient}
\end{equation}

The final expressions differ in both prediction and exit supervision. Expected CE weights prediction gradients by $\pi_d$, whereas DMO uses the target-conditioned responsibilities $r_d$. Expected CE's exit term has the REINFORCE form with advantage $\bar\ell-\ell_d$ \citep{williams1992simple}. DMO's exit term equals $\nabla_\theta\mathrm{KL}(\mathrm{sg}(r)\|\pi)$, where stop-gradient holds the current posterior fixed, training the exit distribution toward that posterior.

\subsection{Surrogate Objectives}
\label{app:surrogates}

We construct surrogate objectives that separate prediction and exit supervision while preserving the original parameter gradients. Here $\mathrm{sg}(\cdot)$ denotes stop-gradient.

\paragraph{Expected CE.}
Define $A_d=\bar\ell-\ell_d$ and let:
\begin{equation}
  \mathcal S_{\mathrm{Exp\text{-}CE}}
  =\sum_d\mathrm{sg}(\pi_d)\ell_d
  -\sum_d\mathrm{sg}(\pi_dA_d)\log\pi_d.
  \label{eq:app-ce-surrogate}
\end{equation}
Differentiating gives:
\begin{equation}
  \begin{aligned}
    &\nabla_\theta\mathcal S_{\mathrm{Exp\text{-}CE}}\\
    &=\sum_d\pi_d\nabla_\theta\ell_d
      -\sum_d\pi_dA_d\nabla_\theta\log\pi_d\\
    &=\sum_d\pi_d\nabla_\theta\ell_d
      +\sum_d\pi_d(\ell_d-\bar\ell)
      \nabla_\theta\log\pi_d\\
    &=\nabla_\theta\mathcal L_{\mathrm{Exp\text{-}CE}}.
  \end{aligned}
  \label{eq:app-ce-surrogate-gradient}
\end{equation}
The last equality follows from Equation~\ref{eq:app-ce-gradient}.

\paragraph{DMO.}
Using the current posterior responsibilities as prediction weights and exit targets, define:
\begin{equation}
  \mathcal S_{\mathrm{DMO}}
  =\sum_d\mathrm{sg}(r_d)\ell_d
  +\mathrm{KL}(\mathrm{sg}(r)\|\pi).
  \label{eq:app-dmo-surrogate}
\end{equation}
Differentiation gives:
\begin{equation}
  \begin{aligned}
    &\nabla_\theta\mathcal S_{\mathrm{DMO}}\\
    &=\nabla_\theta\sum_d\mathrm{sg}(r_d)
      \left(\ell_d+\log\frac{\mathrm{sg}(r_d)}{\pi_d}\right)\\
    &=\sum_dr_d\nabla_\theta
      \left(\ell_d+\log\frac{\mathrm{sg}(r_d)}{\pi_d}\right)\\
    &=\sum_dr_d\left(\nabla_\theta\ell_d
      -\nabla_\theta\log\pi_d\right)\\
    &=\sum_dr_d\nabla_\theta\ell_d
      -\sum_dr_d\nabla_\theta\log\pi_d\\
    &=\nabla_\theta\mathcal L_{\mathrm{DMO}}.
  \end{aligned}
  \label{eq:app-dmo-surrogate-gradient}
\end{equation}
The last equality follows from Equation~\ref{eq:app-dmo-gradient}.

For expected CE, prediction losses are weighted by exit probabilities, while exit supervision is driven by relative-loss advantages. For DMO, the same posterior responsibilities weight the prediction losses and serve as targets for the exit distribution.

\subsection{Variational Interpretation of the Objectives}
\label{app:variational}

\paragraph{A common variational framework.}
For a depth prior $\rho$, the mixture likelihood and its posterior are:
\begin{equation}
  \begin{aligned}
    p_\rho(y\,|\,x)&=\sum_d\rho_d(x)p_d(y\,|\,x),\\
    r_d^\rho(x,y)&=\frac{\rho_d(x)p_d(y\,|\,x)}{p_\rho(y\,|\,x)}.
  \end{aligned}
  \label{eq:app-general-mixture}
\end{equation}
For any distribution $q$ over depths, define the variational objective and expand its KL term:
\begin{equation}
  \begin{aligned}
    &\mathcal F_\rho(q)\\
    &=\sum_dq_d\ell_d+\mathrm{KL}(q\|\rho)\\
    &=\sum_dq_d\ell_d+\sum_dq_d\log\frac{q_d}{\rho_d}\\
    &=\sum_dq_d\left(\ell_d+\log\frac{q_d}{\rho_d}\right)\\
    &=\sum_dq_d\left(-\log p_d(y\,|\,x)
      +\log\frac{q_d}{\rho_d}\right)\\
    &=\sum_dq_d\log\frac{q_d}{\rho_dp_d(y\,|\,x)}\\
    &=\sum_dq_d\log\frac{q_d}{r_d^\rho p_\rho(y\,|\,x)}\\
    &=\sum_dq_d\left(\log\frac{q_d}{r_d^\rho}
      -\log p_\rho(y\,|\,x)\right)\\
    &=-\log p_\rho(y\,|\,x)\sum_dq_d
      +\sum_dq_d\log\frac{q_d}{r_d^\rho}\\
    &=-\log p_\rho(y\,|\,x)
      +\sum_dq_d\log\frac{q_d}{r_d^\rho}\\
    &=-\log p_\rho(y\,|\,x)+\mathrm{KL}(q\|r^\rho).
  \end{aligned}
  \label{eq:app-variational-identity}
\end{equation}
Thus $-\mathcal F_\rho(q)$ is an evidence lower bound (ELBO) on $\log p_\rho(y\,|\,x)$, tight at $q=r^\rho$ \citep{blei2017variational}.

\paragraph{DMO: the exit distribution is the prior.}
For DMO, set $\rho=\pi$. The minimum over $q$ is attained at the exact posterior $r$ from Equation~\ref{eq:posterior-responsibility}:
\begin{equation}
  \mathcal L_{\mathrm{DMO}}
  =\min_q\mathcal F_\pi(q)=\mathcal F_\pi(r).
  \label{eq:app-dmo-variational}
\end{equation}
DMO equals the negative ELBO at the exact posterior $q=r$, where the bound is tight.

\paragraph{Ouro: the exit distribution is the variational distribution.}
Ouro's variational interpretation sets $\rho=u$, where $u$ is the uniform distribution over depths, and $q=\pi$ \citep{zhu2025ouro}. Using $\mathrm{KL}(\pi\|u)=\log D-H(\pi)$:
\begin{equation}
  \begin{aligned}
    \mathcal L_{\mathrm{Ouro}}
    &=\sum_d\pi_d\ell_d+\beta\mathrm{KL}(\pi\|u)-\beta\log D\\
    &=\mathcal F_u(\pi)+(\beta-1)\mathrm{KL}(\pi\|u)-\beta\log D.
  \end{aligned}
  \label{eq:app-ouro-uniform-prior}
\end{equation}
For $\beta=1$, this reduces to:
\begin{equation}
  \left.\mathcal L_{\mathrm{Ouro}}\right|_{\beta=1}
  =\mathcal F_u(\pi)-\log D.
  \label{eq:app-ouro-elbo}
\end{equation}
For $\beta=1$, Ouro's objective equals the negative ELBO at $q=\pi$ up to a constant. The bound is tight only if $\pi=r^u$.

\section{80M WikiText-103 Results and Experimental Details}
\label{app:experimental-details}

\subsection{80M WikiText-103 Results}
\label{app:wikitext80m-results}

Table~\ref{tab:wikitext80m-results} reports validation PPL and mean expected exit depth for the 80M models. DMO alone improves PPL over both expected-CE baselines on both backbones while avoiding boundary-depth collapse.

\begin{table}[htbp]
  \centering
  \small
  \setlength{\tabcolsep}{2.5pt}
  \begin{tabular*}{\columnwidth}{@{\extracolsep{\fill}}llrr@{}}
    \toprule
    Backbone & Training method & \multicolumn{1}{c}{Val. PPL $\downarrow$} & \multicolumn{1}{c@{}}{Depth} \\
    \midrule
    Vanilla & Expected CE + Entropy Reg. & 15.24 & 7.62 \\
            & Expected CE               & 15.94 & 1.00 \\
            & DMO                       & \textbf{15.10} & 7.63 \\
    \midrule
    GRT     & Expected CE + Entropy Reg. & 14.59 & 8.08 \\
            & Expected CE               & 14.34 & 11.99 \\
            & DMO                       & \textbf{13.71} & 8.21 \\
    \bottomrule
  \end{tabular*}
  \caption{Results for 80M-parameter models trained on WikiText-103 with maximum depth 12. Depth denotes mean expected exit depth on the validation set. Bold indicates the best PPL within each backbone.}
  \label{tab:wikitext80m-results}
\end{table}

\paragraph{Batch-level prior regularization.}
Before developing DMO, we explored batch-level prior regularization for expected CE using the same 80M WikiText-103 training setup. For a global training batch with $N_B$ valid prediction positions, the objective is:
\begin{equation}
  \mathcal L_{\mathrm{batch}}
  =\frac{1}{N_B}\sum_{t=1}^{N_B}\mathcal L_{\mathrm{Exp\text{-}CE}}^{(t)}
  +0.1\,\mathcal D(\bar\pi,\rho),
  \label{eq:batch-prior-objective}
\end{equation}
where $\bar\pi$ is the batch-averaged exit distribution and $\rho$ is a fixed prior. We use either $\mathrm{KL}(\bar\pi\|\rho)$ or Jensen--Shannon (JS) divergence. Poisson--lognormal (PLN) priors use parameters $(\bar r,\sigma)$ and are conditioned on depths 1--12. Power-law priors satisfy $\rho_d\propto d^\alpha$; the increasing geometric prior satisfies $\rho_d\propto r^{d-1}$ with $r\approx1.198$, giving a prior mean depth of 8.5.

Table~\ref{tab:batch-prior-results} shows that DMO achieves lower validation PPL than all 11 batch-prior configurations without prior regularization. These gains do not come at the cost of substantially greater depth: compared with the lowest-PPL batch-prior configuration for each backbone, mean exit depth is similar on Vanilla and lower on GRT.

\begin{table}[!htbp]
  \centering
  \small
  \setlength{\tabcolsep}{2.5pt}
  \begin{tabular*}{\columnwidth}{@{\extracolsep{\fill}}lcrr@{}}
    \toprule
    Prior / method & Div. & \multicolumn{1}{c}{Val. PPL $\downarrow$} & \multicolumn{1}{c@{}}{Depth} \\
    \midrule
    \multicolumn{4}{@{}l}{\textit{Vanilla}} \\
    PLN $(7,0.5)$ & KL & 15.33 & 6.73 \\
    PLN $(7,0.5)$ & JS & 15.23 & 7.50 \\
    Power law, $\alpha=0.25$ & JS & 15.29 & 8.18 \\
    Power law, $\alpha=0.5$ & JS & 15.25 & 8.42 \\
    Power law, $\alpha=1$ & JS & 15.24 & 8.80 \\
    Power law, $\alpha=2$ & JS & 15.25 & 9.54 \\
    DMO & -- & \textbf{15.10} & 7.63 \\
    \midrule
    \multicolumn{4}{@{}l}{\textit{GRT}} \\
    PLN $(7,0.5)$ & KL & 14.59 & 6.93 \\
    PLN $(7,0.5)$ & JS & 14.43 & 7.79 \\
    PLN $(9,0.4)$ & JS & 14.42 & 8.51 \\
    Uniform & JS & 14.50 & 8.42 \\
    Geometric, mean $8.5$ & JS & 14.42 & 9.42 \\
    DMO & -- & \textbf{13.71} & 8.21 \\
    \bottomrule
  \end{tabular*}
  \caption{Validation PPL and mean expected exit depth for batch-prior regularization and DMO in the 80M WikiText-103 setting. Bold indicates the best PPL within each backbone.}
  \label{tab:batch-prior-results}
\end{table}

\subsection{Training Details}
\label{app:training-details}

\paragraph{Recurrent backbones.}
Following evidence favoring full-stack looping at fixed parameter and training data budgets \citep{ekbote2026loop}, we use no separate prelude or coda blocks. Let $h_0$ denote the input token embeddings and $F_\theta$ the shared Transformer stack. Vanilla directly iterates the stack:
\begin{equation}
  h_d=F_\theta(h_{d-1}).
  \label{eq:app-vanilla-recurrence}
\end{equation}
GRT \citep{hegazy2026grt} keeps $h_0$ as a fixed anchor and uses the following recurrence:
\begin{equation}
  \begin{aligned}
    \widetilde h_d &= F_\theta\!\left(P([h_{d-1},h_0])\right),\\
    c_d &= \sigma\!\left(g([\mathrm{LN}_h(h_{d-1}),\mathrm{LN}_0(h_0)])\right),\\
    h_d &= c_d\odot h_{d-1}+(1-c_d)\odot\widetilde h_d.
  \end{aligned}
  \label{eq:app-grt-recurrence}
\end{equation}
Here $P$ is a learned affine projection, $g$ is a two-layer SiLU MLP, and $\mathrm{LN}_h$ and $\mathrm{LN}_0$ are separate LayerNorm modules.

All models use the SmolLM2-135M tokenizer \citep{allal2025smollm} with a vocabulary of 49,152 tokens. The vocabulary projection shares weights with the input embeddings. Learned-exit models share a linear exit head across depths. Table~\ref{tab:training-configurations} lists the configurations at all three scales.

\begin{table}[htbp]
  \centering
  \small
  \setlength{\tabcolsep}{2.5pt}
  \begin{tabular*}{\columnwidth}{@{\extracolsep{\fill}}lrrr@{}}
    \toprule
    Configuration & \multicolumn{1}{c}{WikiText-103} & \multicolumn{2}{c@{}}{FineWeb-Edu} \\
    \midrule
    Model size              & 80M & 135M & 1B \\
    Layers per loop         & 6 & 7 & 20 \\
    Hidden size             & 768 & 1,024 & 2,048 \\
    Attention heads         & 12 & 16 & 32 \\
    FFN intermediate size   & 2,048 & 2,560 & 5,120 \\
    Maximum depth           & 12 & 8 & 8 \\
    \midrule
    Sequence length         & 1,024 & 2,048 & 2,048 \\
    Global batch size       & 48 & 256 & 256 \\
    Training steps          & 30,000 & 22,000 & 160,000 \\
    Training tokens         & 1.5B & 11.5B & 83.9B \\
    Peak learning rate      & $2\times10^{-4}$ & $6\times10^{-4}$ & $3\times10^{-4}$ \\
    Warmup steps            & 2,000 & 2,000 & 2,000 \\
    Final learning rate     & $1.3\times10^{-4}$ & $6\times10^{-5}$ & $3\times10^{-5}$ \\
    Weight decay            & $10^{-4}$ & $0.1$ & $0.1$ \\
    \bottomrule
  \end{tabular*}
  \caption{Architecture and training configurations. Maximum depth refers to learned-exit models.}
  \label{tab:training-configurations}
\end{table}

All models are trained with AdamW, using $(\beta_1,\beta_2)=(0.9,0.95)$, gradient clipping at a global norm of 1.0, and training seed 42. We use linear warmup followed by cosine decay. Entropy-regularized variants use $\beta=0.1$. During GRT training, independent $\mathcal N(0,0.1^2)$ noise is added to the state input of $P$ and the gate logits; the gate temperature is 1.0.

For the GRT uniform-depth baseline, we sample one depth uniformly from 1--15 per optimizer step and train using the prediction at that depth. Its expected training depth is 8, matching the number of loops unrolled by the 135M learned-exit models.

\subsection{Evaluation Protocol}
\label{app:evaluation-protocol}

\paragraph{Language modeling.}
We evaluate the 80M models on the WikiText-103 validation set, while the 135M and 1B models are evaluated on both the FineWeb-Edu and WikiText-103 validation sets. For $N$ scored target tokens, the token-level PPL is computed as:
\begin{equation}
  \mathrm{PPL}
  =\exp\!\left(-\frac{1}{N}\sum_{i=1}^{N}\log p(y_i\,|\,x_i)\right).
  \label{eq:app-evaluation-ppl}
\end{equation}

\paragraph{LAMBADA.}
We evaluate the 135M and 1B models on the LAMBADA test set, scoring the final word conditioned on the preceding text. We sum log probabilities over the target word's subword tokens and compute word-level PPL by exponentiating the average negative log-likelihood across examples.

\paragraph{CORE and CORE-Extended.}
We evaluate CORE and CORE-Extended \citep{li2024datacomp} following the evaluation protocol of Parcae \citep{prairie2026parcae}. CORE and CORE-Extended contain 22 and 46 task configurations respectively. We normalize each task score $s$ as $(s-b)/(1-b)$, where $b$ is the expected score under random guessing. We average normalized scores across tasks and report mean $\pm$ std over evaluation seeds 1234, 2345, and 3456.

\section{Prediction Trajectories and Post-exit Lookahead}
\label{app:depthwise-predictions}

\subsection{Prediction Trajectories Across Depths}
\label{app:prediction-trajectories}

\begin{figure*}[p]
  \centering
  \includegraphics[width=\textwidth]{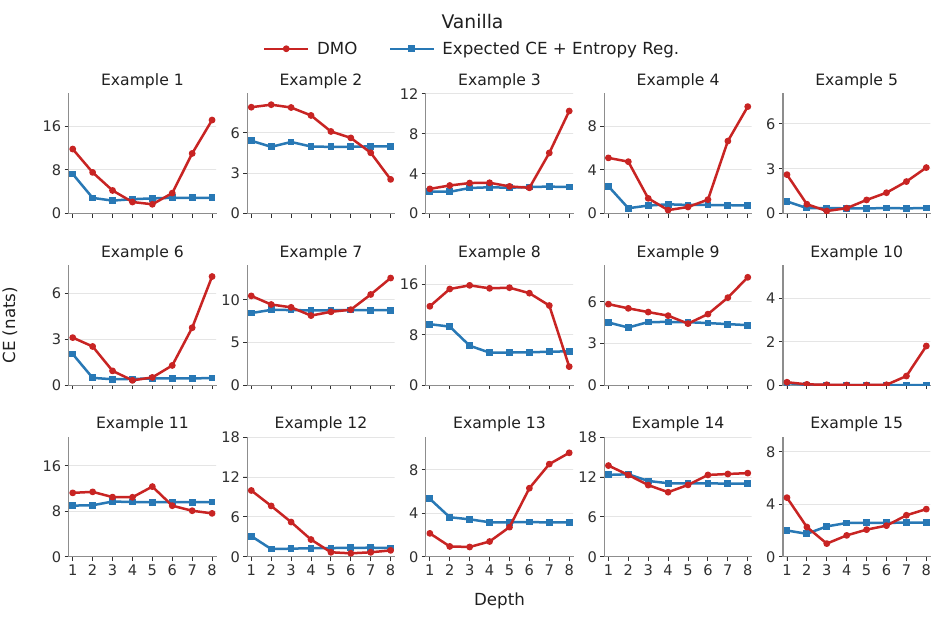}
  \caption{Per-depth target-token CE for Vanilla 135M models at 15 shared validation positions.}
  \label{fig:vanilla-ce-trajectories}
\end{figure*}

\begin{figure*}[p]
  \centering
  \includegraphics[width=\textwidth]{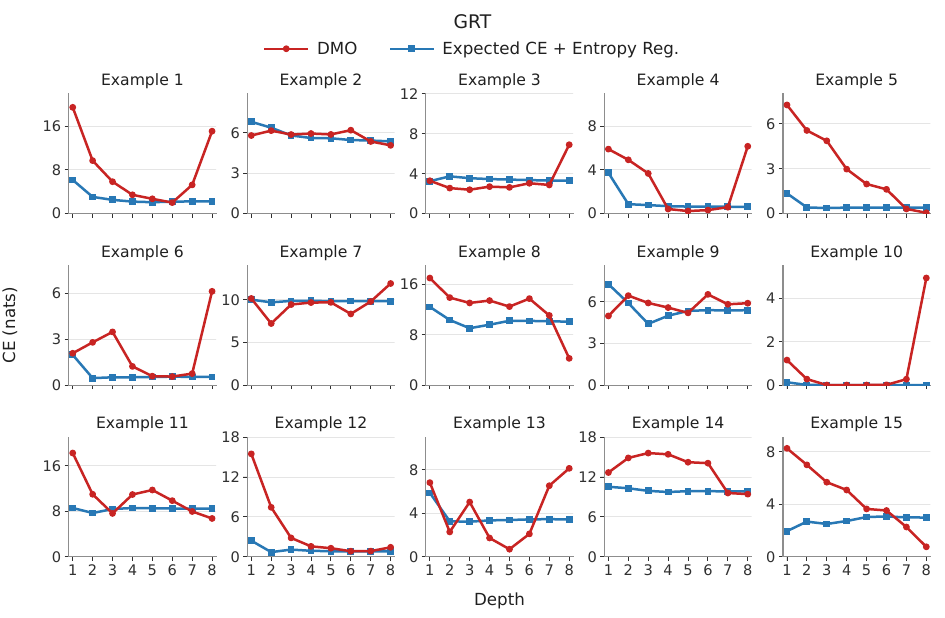}
  \caption{Per-depth target-token CE for GRT 135M models at the same positions as Figure~\ref{fig:vanilla-ce-trajectories}.}
  \label{fig:grt-ce-trajectories}
\end{figure*}

Figures~\ref{fig:vanilla-ce-trajectories} and~\ref{fig:grt-ce-trajectories} show per-depth CE trajectories for all four models at the same 15 uniformly sampled FineWeb-Edu validation positions.

\subsection{Post-exit Lookahead in GRT}
\label{app:grt-lookahead}

\begin{figure*}[!t]
  \centering
  \includegraphics[width=\textwidth]{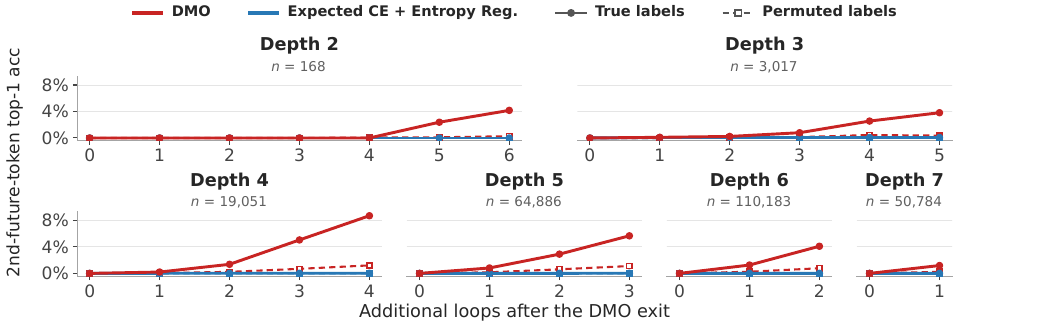}
  \caption{Post-exit lookahead in GRT 135M models, with the same plotting conventions as Figure~\ref{fig:post-exit-lookahead}. Exit depth 1 is omitted because it is never the most probable exit depth among the sampled positions.}
  \label{fig:grt-post-exit-lookahead}
\end{figure*}

We apply the protocol of Section~\ref{sec:post-exit-lookahead} to GRT using the same initial validation positions as for Vanilla. Figure~\ref{fig:grt-post-exit-lookahead} shows that DMO exceeds its matched permutation control at the final loop in all 6 non-empty exit-depth groups, while the entropy-regularized expected-CE baseline remains near zero. Pooled across 248,089 matched positions, DMO's final-loop accuracy is 5.5 times that of its matched permutation control.

\subsection{Objective Properties Relevant to Lookahead}
\label{app:lookahead-objective-properties}

We examine two objective properties that help explain why later loops can depart from the next-token target. We use the notation of Section~\ref{sec:dmo} at a fixed context--target pair $(x,y)$ and suppress the context argument. Both comparisons hold the exit distribution $\pi$ fixed, so entropy regularization affects neither the prediction derivatives nor the loss differences below.

\paragraph{Pressure to preserve the current target.}
Let $u_{d,v}$ denote the vocabulary logit for token $v$ at depth $d$. Applying the chain rule to the prediction weights in Equation~\ref{eq:prediction-weights} gives:
\begin{equation}
  \begin{aligned}
    \frac{\partial\mathcal L_{\mathrm{Exp\text{-}CE}}}{\partial u_{d,v}}
    &=\pi_d\bigl(p_d(v)-\mathbf 1[v=y]\bigr),\\
    \frac{\partial\mathcal L_{\mathrm{DMO}}}{\partial u_{d,v}}
    &=r_d\bigl(p_d(v)-\mathbf 1[v=y]\bigr).
  \end{aligned}
  \label{eq:app-lookahead-logit-gradients}
\end{equation}
At the same predictions and exits, the weights satisfy $r_d=\pi_d\frac{p_d(y)}{p(y)}$. If other depths keep $p(y)$ lower bounded by $c>0$, then as $p_d(y)\to0$, DMO's gradient on the target logit tends to $0$, whereas the expected-CE gradient approaches $-\pi_d$. Thus, at a depth with positive exit probability, expected CE continues to push the prediction toward the current target even as DMO's corresponding pressure is reduced.

\paragraph{The cost of changing later predictions.}
The gradient comparison describes the pressure to preserve the current target. We next bound the cost of changing later predictions. Choose an exit depth $e<D$ and define the early contribution to $p(y)$ and the remaining exit probability mass:
\begin{equation}
  A=\sum_{d\le e}\pi_dp_d(y)>0,
  \qquad
  \varepsilon=\sum_{d>e}\pi_d.
  \label{eq:app-lookahead-early-tail}
\end{equation}
Keep the exit probabilities fixed and change only the vocabulary distributions at depths \mbox{$d>e$}, leaving those through depth $e$ unchanged. Let $B=\sum_{d>e}\pi_dp_d(y)$ and $B'=\sum_{d>e}\pi_dp'_d(y)$ be the original and changed contributions of the later depths to $p(y)$. Since $0\le p_d(y),p'_d(y)\le1$, the definition of $\varepsilon$ gives:
\begin{equation}
  \begin{aligned}
    0\le B
    &=\sum_{d>e}\pi_dp_d(y)
      \le\sum_{d>e}\pi_d=\varepsilon,\\
    0\le B'
    &=\sum_{d>e}\pi_dp'_d(y)
      \le\sum_{d>e}\pi_d=\varepsilon.
  \end{aligned}
  \label{eq:app-lookahead-tail-contribution}
\end{equation}
The resulting loss change is bounded by:
\begin{equation}
  \begin{aligned}
    \left|\mathcal L'_{\mathrm{DMO}}-\mathcal L_{\mathrm{DMO}}\right|
    &=\left|-\log p'(y)+\log p(y)\right|\\
    &=\left|\log\frac{A+B}{A+B'}\right|\\
    &\le\log\frac{A+\varepsilon}{A}\\
    &=\log\left(1+\frac{\varepsilon}{A}\right).
  \end{aligned}
  \label{eq:app-lookahead-loss-bound}
\end{equation}
Thus, when the remaining exit mass $\varepsilon$ is small relative to the early contribution $A$, even large changes in later predictions have a small mixture-likelihood cost. By contrast, expected CE contains $-\pi_d\log p'_d(y)$ at each later depth: with $\pi_d>0$, this term diverges as $p'_d(y)\to0$. It therefore has no analogous finite bound when such a later prediction changes and the predictions through depth $e$ remain fixed.

\paragraph{Connection to lookahead.}
Through causal attention, the loss for predicting $x_{t+2}$ from position $t+1$ can encourage the hidden states at position $t$ to encode context useful for that prediction. We hypothesize that DMO's weaker pressure to preserve the current target gives later loops more room to use this information in their vocabulary predictions. This offers a possible explanation for the shift in top prediction observed at some positions, from the next token at exit to the second future token after additional loops on the same input (Section~\ref{sec:post-exit-lookahead}).

\subsection{Examples of Lookahead}
\label{app:lookahead-examples}

Figure~\ref{fig:lookahead-examples} provides two concrete examples of the lookahead behavior discussed in Section~\ref{sec:post-exit-lookahead}.

\begin{figure*}[!t]
  \centering
  \definecolor{lookaheadink}{HTML}{4D5969}
  \definecolor{lookaheadline}{HTML}{D8DFE8}
  \definecolor{lookaheadpaper}{HTML}{F3F6FA}
  \definecolor{lookaheadred}{HTML}{C82423}
  \definecolor{lookaheadwarm}{HTML}{FAEEEC}
  \newcommand{\lookaheadlabel}[1]{{\footnotesize\sffamily\bfseries\color{lookaheadink}#1}}
  \newcommand{\lookaheadhit}[1]{\textcolor{lookaheadred}{\textbf{\texttt{#1}}}}
  \newcommand{\lookaheadwithprob}[2]{\shortstack{#1\\{\scriptsize\color{lookaheadink}#2\%}}}
  \newcommand{\lookaheadcontext}[2]{%
    \begingroup
    \setlength{\fboxsep}{8pt}%
    \colorbox{lookaheadpaper}{%
      \parbox{\dimexpr\linewidth-2\fboxsep\relax}{%
        \setlength{\tabcolsep}{0pt}%
        \begin{tabular}{@{}l@{\hspace{9pt}}l@{}}
          \makebox[77pt][l]{\lookaheadlabel{Input excerpt}} &
            \parbox[t]{\dimexpr\linewidth-86pt\relax}{\small\raggedright #1} \\[4pt]
          \lookaheadlabel{Reference text} &
            \parbox[t]{\dimexpr\linewidth-86pt\relax}{\small\raggedright #2}
        \end{tabular}%
      }%
    }%
    \endgroup\par
  }
  \newcommand{\lookaheadtrajectory}[1]{%
    \lookaheadlabel{Top-1 prediction at each loop}\par\vspace{3pt}
    \begingroup
    \small\setlength{\tabcolsep}{0pt}\renewcommand{\arraystretch}{1.25}%
    \begin{tabular}{@{}*{8}{>{\centering\arraybackslash}p{.125\linewidth}}@{}}
      \arrayrulecolor{lookaheadline}\toprule
      \footnotesize 1 & \footnotesize 2 & \footnotesize 3 & \footnotesize 4 &
      \footnotesize 5 & \footnotesize 6 & \footnotesize 7 & \footnotesize 8 \\
      \midrule
      #1 \\
      \bottomrule
    \end{tabular}\par
    \endgroup
  }
  \newcommand{\lookaheadranks}[2]{%
    \begin{minipage}[t]{.48\linewidth}
      \lookaheadlabel{#1}\par\vspace{3pt}
      \begingroup
      \small\setlength{\tabcolsep}{4pt}\renewcommand{\arraystretch}{1.09}%
      \begin{tabular*}{\linewidth}{@{\extracolsep{\fill}\hspace{5pt}}rlr@{\hspace{5pt}}}
        \arrayrulecolor{lookaheadline}\toprule
        \footnotesize Rank & \footnotesize Token & \footnotesize Probability (\%) \\
        \midrule
        #2
        \bottomrule
      \end{tabular*}%
      \endgroup
    \end{minipage}%
  }
  \begin{minipage}{\linewidth}
    \raggedright
    \textbf{(a) Vanilla}\par\vspace{4pt}
    \lookaheadcontext{Many families haven't had the resources to purchase and prepare healthful foods they need. This leads to obesity and related diseases \textbf{such}}
      {\texttt{as} \textbf{\texttt{diabetes}} and cardiovascular disease \ldots}
    \vspace{6pt}
    \lookaheadtrajectory{\lookaheadwithprob{\texttt{as}}{99.96} &
      \lookaheadwithprob{\texttt{as}}{99.81} &
      \lookaheadwithprob{\texttt{as}}{99.92} &
      \lookaheadwithprob{\texttt{as}}{87.94} &
      \lookaheadwithprob{\texttt{chronic}}{6.27} &
      \cellcolor{lookaheadwarm}\lookaheadwithprob{\lookaheadhit{diabetes}}{53.24} &
      \cellcolor{lookaheadwarm}\lookaheadwithprob{\lookaheadhit{diabetes}}{56.33} &
      \cellcolor{lookaheadwarm}\lookaheadwithprob{\lookaheadhit{diabetes}}{33.17}}
    \vspace{7pt}
    \lookaheadranks{Top-5 tokens at loop 1}{%
      1 & \texttt{as} & 99.962 \\
      2 & \texttt{a} & 0.011 \\
      3 & \texttt{that} & 0.003 \\
      4 & \texttt{As} & 0.003 \\
      5 & \texttt{\textbackslash n} & 0.002 \\
    }\hfill
    \lookaheadranks{Top-5 tokens at loop 8}{%
      1 & \lookaheadhit{diabetes} & \textbf{\textcolor{lookaheadred}{33.171}} \\
      2 & \texttt{heart} & 28.791 \\
      3 & \texttt{type} & 12.703 \\
      4 & \texttt{cardiovascular} & 5.175 \\
      5 & \texttt{high} & 5.133 \\
    }\par
    \vspace{13pt}
    \textbf{(b) GRT}\par\vspace{4pt}
    \lookaheadcontext{In the Art of Rhetoric, Aristotle stated that \textquotedblleft The epideictic style is especially suited to written compositions, for its function is reading.\textquotedblright
      \par\emph{How to Employ Topics of Praise and Blame}\par\textbf{According}}
      {\texttt{to} \textbf{\texttt{Aristotle}}’s conception of epideixis, \ldots}
    \vspace{6pt}
    \lookaheadtrajectory{\lookaheadwithprob{\texttt{to}}{81.39} &
      \lookaheadwithprob{\texttt{to}}{99.86} &
      \lookaheadwithprob{\texttt{to}}{99.51} &
      \lookaheadwithprob{\texttt{to}}{99.48} &
      \lookaheadwithprob{\texttt{to}}{99.27} &
      \lookaheadwithprob{\texttt{to}}{99.24} &
      \lookaheadwithprob{\texttt{to}}{88.71} &
      \cellcolor{lookaheadwarm}\lookaheadwithprob{\lookaheadhit{Aristotle}}{75.68}}
    \vspace{7pt}
    \lookaheadranks{Top-5 tokens at loop 1}{%
      1 & \texttt{to} & 81.389 \\
      2 & \texttt{the} & 7.075 \\
      3 & \texttt{a} & 3.292 \\
      4 & \texttt{,} & 0.566 \\
      5 & \texttt{at} & 0.491 \\
    }\hfill
    \lookaheadranks{Top-5 tokens at loop 8}{%
      1 & \lookaheadhit{Aristotle} & \textbf{\textcolor{lookaheadred}{75.683}} \\
      2 & \texttt{the} & 2.170 \\
      3 & \texttt{Plato} & 1.238 \\
      4 & \texttt{Aristot} & 0.845 \\
      5 & \texttt{(} & 0.365 \\
    }\par
  \end{minipage}
  \caption{Lookahead behavior in two examples from 135M models trained with DMO. For a fixed input prefix, we read the top prediction at each loop and the top five tokens at loops 1 and 8 from the original vocabulary head. Probabilities are computed over the full vocabulary. Red marks predictions that match the second future token.}
  \label{fig:lookahead-examples}
\end{figure*}

In Figure~\ref{fig:lookahead-examples}(a), the Vanilla model trained with DMO ranks \emph{diabetes} first from loop 6 onward, while the model trained with entropy-regularized expected CE ranks \emph{as} first at every loop. In Figure~\ref{fig:lookahead-examples}(b), the GRT model trained with DMO ranks \emph{Aristotle} first at loop 8 with a probability of 75.68\%, illustrating how lookahead can emerge in later loops under next-token supervision alone.

\begin{table*}[!t]
  \centering
  \begingroup
  \small
  \newcommand{\latdepth}[2]{#1\,{\scriptsize(#2)}}
  \setlength{\tabcolsep}{2pt}
  \renewcommand{\arraystretch}{1.0}
  \begin{tabular*}{\textwidth}{@{\extracolsep{\fill}}llccccc@{}}
    \toprule
    & & \multicolumn{2}{c}{Synchronous exact}
        & \multicolumn{1}{c}{Asynchronous exact}
        & \multicolumn{2}{c}{Exit-depth KV cache reuse} \\
    \cmidrule(lr){3-4}\cmidrule(lr){5-5}\cmidrule(l){6-7}
    Backbone & Objective
      & \multicolumn{1}{c}{Latency $\downarrow$}
      & \multicolumn{1}{c}{FLOPs $\downarrow$}
      & \multicolumn{1}{c}{Latency $\downarrow$}
      & \multicolumn{1}{c}{Latency $\downarrow$}
      & \multicolumn{1}{c@{}}{FLOPs $\downarrow$} \\
    \midrule
    Vanilla & DMO
      & \latdepth{6.20}{5.06} & 0.7264
      & \latdepth{4.60}{5.06}
      & \latdepth{4.39}{5.35} & 0.5269 \\
      & Expected CE + Entropy Reg.
      & \latdepth{6.20}{5.51} & 0.7376
      & \latdepth{4.86}{5.51}
      & \latdepth{4.60}{5.64} & 0.5604 \\
    \midrule
    GRT & DMO
      & \latdepth{6.64}{6.04} & 0.7700
      & \latdepth{5.53}{6.04}
      & \latdepth{5.36}{6.20} & 0.6459 \\
      & Expected CE + Entropy Reg.
      & \latdepth{6.64}{5.65} & 0.7726
      & \latdepth{5.28}{5.65}
      & \latdepth{5.10}{5.87} & 0.6005 \\
    \bottomrule
  \end{tabular*}
  \endgroup
  \caption{Absolute decoding costs of the 135M models. Latency is in ms/token and matrix FLOPs in T/sample. Parentheses give mean sampled exit depths. FLOPs include prefill.}
  \label{tab:decoding-absolute-costs}
\end{table*}

\section{Text Generation Details}
\label{app:generation-decoding-details}

\subsection{Generation Setup}
\label{app:generation-setup}

All three decoding protocols compute all 8 loops during prefill and use full-vocabulary sampling at temperature 1, without top-$k$/top-$p$ filtering or repetition penalties. We use generation seeds 1234, 2345, and 3456 and stop generation at EOS or the 512-token cap.

\subsection{Efficiency Measurements}
\label{app:efficiency-measurements}

Measurements use NVIDIA A100-SXM4-80GB GPUs with batch size 1 and BF16 matrix operations. For each model and generation seed, we distribute the 5,000 prompts across 8 GPUs. Each physical GPU processes the same subset under all three decoding protocols. Table~\ref{tab:decoding-absolute-costs} gives the absolute costs underlying Table~\ref{tab:decoding-efficiency}.

\paragraph{Latency.}
For each seed, we compute the mean time between consecutive token emissions across all generated sequences. It excludes time to the first token and final background completion. We also average sampled exit depths over all generated tokens within each seed. Both metrics are then averaged equally across seeds. Speedup is the mean latency of synchronous exact decoding divided by that of the corresponding protocol.

\paragraph{FLOPs.}
We count matrix-multiplication FLOPs, including prefill and asynchronous background computation. We compute each protocol's mean FLOPs $F$ by averaging first across sequences within each seed and then equally across seeds. FLOPs savings are $1-F_{\mathrm{reuse}}/F_{\mathrm{sync}}$.

\paragraph{KV memory.}
Following \citet{mishra2026enabling}, we count the distinct KV entries retained under KV cache reuse across all sequences and seeds. Let $N=15{,}000$ be the total number of sequences, $K$ the total number of decode input positions, and $e_i$ the sampled exit depth at position $i$. With $P=64$ prefix tokens and $D=8$ loops, we compute KV memory savings relative to the cache size that exact decoding would require for these sequences:
\begin{equation}
  1-\frac{NPD+\sum_{i=1}^{K}e_i}{NPD+KD}.
  \label{eq:kv-memory-savings}
\end{equation}

\subsection{MAUVE Computation}
\label{app:mauve-computation}

We compute MAUVE \citep{pillutla2021mauve} using the authors' official implementation (\texttt{mauve-text} 0.4.0) with GPT-2 Large features extracted from each prompt concatenated with its capped continuation. The MAUVE computation seed is fixed at 0.

\clearpage
\twocolumn[{%
\begin{minipage}{\textwidth}
  \captionsetup{type=table}
  \centering
  \small
  \setlength{\tabcolsep}{3pt}
  \begin{tabular*}{\textwidth}{@{\extracolsep{\fill}}llrrrrrr@{}}
    \toprule
    & & & \multicolumn{3}{c}{Perplexity $\downarrow$}
    & \multicolumn{2}{c@{}}{PPL reduction $\uparrow$} \\
    \cmidrule(lr){4-6}\cmidrule(l){7-8}
    Backbone & Training objective & $I(X;Z)$ & Learned & Mean & \multicolumn{1}{c}{Shuffled} & vs.\ Mean & vs.\ Shuffled \\
    \midrule
    Vanilla & Expected CE + Entropy Reg. & 0.05 & 16.254 & 16.309 & 16.334 $\pm$ 0.001 & 0.34\% & 0.49\% \\
     & DMO & 0.48 & \textbf{15.315} & 19.000 & 25.686 $\pm$ 0.036 & \textbf{19.39}\% & \textbf{40.38}\% \\
    \midrule
    GRT & Expected CE + Entropy Reg. & 0.05 & 15.836 & 15.880 & 15.912 $\pm$ 0.002 & 0.28\% & 0.48\% \\
     & DMO & 0.31 & \textbf{14.884} & 16.506 & 18.901 $\pm$ 0.018 & \textbf{9.83}\% & \textbf{21.25}\% \\
    \bottomrule
  \end{tabular*}
  \caption{Exit ablations on the 409,600 positions from Section~\ref{sec:depth-allocation}. $I(X;Z)$ is in nats. Shuffled PPL is reported as mean $\pm$ standard deviation over 64 permutations. Bold marks the best learned PPL and largest reductions per~backbone.}
  \label{tab:exit-ablations}
\end{minipage}\par\medskip
}]
\section{Further Analysis of Input-Dependent Depth Allocation}
\label{app:exit-analysis}

\subsection{Mutual Information and Per-Token Entropy Regularization}
\label{app:exit-mi}

\paragraph{Mutual information between input context and exit depth.}
Let $(X,Y)$ denote the context--target pair at a uniformly sampled prediction position and $Z$ the exit depth sampled from $\pi(X)$. Then $P(d\,|\,x)=\pi_d(x)$ and $P(d)=\mathrm{E}_X[\pi_d(X)]=\bar\pi_d$. Expanding $I(X;Z)$ gives:
\begin{equation}
  \begin{aligned}
    &I(X;Z)\\
    &=\sum_{x,d}P(x,d)\log\frac{P(x,d)}{P(x)P(d)}\\
    &=\sum_{x,d}P(x)P(d\,|\,x)\log\frac{P(d\,|\,x)}{P(d)}\\
    &=\sum_x P(x)\sum_d\pi_d(x)\log\frac{\pi_d(x)}{\bar\pi_d}\\
    &=\sum_x P(x)\mathrm{KL}(\pi(x)\|\bar\pi)\\
    &=\mathrm{E}_X[\mathrm{KL}(\pi(X)\|\bar\pi)].
  \end{aligned}
  \label{eq:exit-mi}
\end{equation}
This is the mean KL divergence in Section~\ref{sec:depth-allocation}.

\paragraph{Decomposition of Ouro's entropy regularizer.}
To see how Ouro's entropy regularizer affects this dependence, we expand the expected entropy of the exit distribution:
\begin{align}
    &\mathrm{E}_X[H(\pi(X))]\notag\\
    &=-\mathrm{E}_X\sum_d\pi_d(X)\log\pi_d(X)\notag\\
    &=-\mathrm{E}_X\sum_d\pi_d(X)\left(\log\frac{\pi_d(X)}{\bar\pi_d}+\log\bar\pi_d\right)\notag\\
    &=-\mathrm{E}_X[\mathrm{KL}(\pi(X)\|\bar\pi)]-\sum_d\mathrm{E}_X[\pi_d(X)]\log\bar\pi_d\notag\\
    &=-I(X;Z)-\sum_d\bar\pi_d\log\bar\pi_d\notag\\
    &=H(\bar\pi)-I(X;Z).
  \label{eq:exit-mi-entropy}
\end{align}
Here we use Equation~\ref{eq:exit-mi} and the definition of $\bar\pi$.

Taking the expectation of Ouro's training objective (Equation~\ref{eq:entropy-regularized-ce}) over $(X,Y)$ and applying Equation~\ref{eq:exit-mi-entropy}, we can now write:
\begin{align}
    &\mathrm{E}_{X,Y}[\mathcal L_{\mathrm{Ouro}}]\notag\\
    &=\mathrm{E}_{X,Y}\bigl[\textstyle\sum_d\pi_d(X)\ell_d(X,Y)-\beta H(\pi(X))\bigr]\notag\\
    &=\mathrm{E}_{X,Y}[\mathcal L_{\mathrm{Exp\text{-}CE}}]-\beta\mathrm{E}_X[H(\pi(X))]\label{eq:entropy-mi}\\
    &=\mathrm{E}_{X,Y}[\mathcal L_{\mathrm{Exp\text{-}CE}}]-\beta H(\bar\pi)+\beta I(X;Z).\notag
\end{align}
For $\beta>0$, the regularizer encourages high entropy of the marginal exit distribution while penalizing dependence between input context and exit depth.

\subsection{Exit Distribution Ablations}
\label{app:exit-ablations}

Even perfect alignment with oracle depth can yield little benefit if all depths assign similar probabilities to the target token. For each 135M model, we fix per-depth predictions and vary only the exit weights $q_{i,d}$ at the $N=409{,}600$ positions in Section~\ref{sec:depth-allocation}:
\begin{equation}
  \mathcal L(q)=-\frac{1}{N}\sum_{i=1}^N
    \log\sum_{d=1}^D q_{i,d}\,p_d(y_i\,|\,x_i).
  \label{eq:exit-ablation-nll}
\end{equation}

\textbf{Learned} uses $q_i=\pi(x_i)$, \textbf{Mean} uses $q_i=\bar\pi$, and \textbf{Shuffled} uses $q_i=\pi(x_{\sigma(i)})$. Using seed 42, we draw 64 permutations $\sigma$ uniformly at random and apply them to all four models.

With $\mathrm{PPL}_q=\exp(\mathcal L(q))$, we report the relative PPL reduction $1-\mathrm{PPL}_{\mathrm{Learned}}/\mathrm{PPL}_q$ for each control $q$. For Shuffled, the denominator is the mean PPL over the 64 permutations.

Under DMO, using learned exits reduces PPL by \mbox{9.8--19.4\%} relative to Mean and \mbox{21.3--40.4\%} relative to Shuffled (Table~\ref{tab:exit-ablations}). All corresponding reductions under entropy-regularized expected CE are below~0.5\%.

Mean removes the variation measured in Section~\ref{sec:depth-allocation}. Shuffling preserves it while randomly reassigning exit distributions to inputs. The gains over both controls suggest that the alignment in \mbox{Figure}~\ref{fig:oracle-depth-exits} translates into better predictions under~DMO.
\clearpage
\twocolumn[{%
\begin{minipage}{\textwidth}
\section{Relation to Mixtures of Experts and Mixtures of Softmaxes}
\captionsetup{type=figure}
\centering
\includegraphics[width=\linewidth]{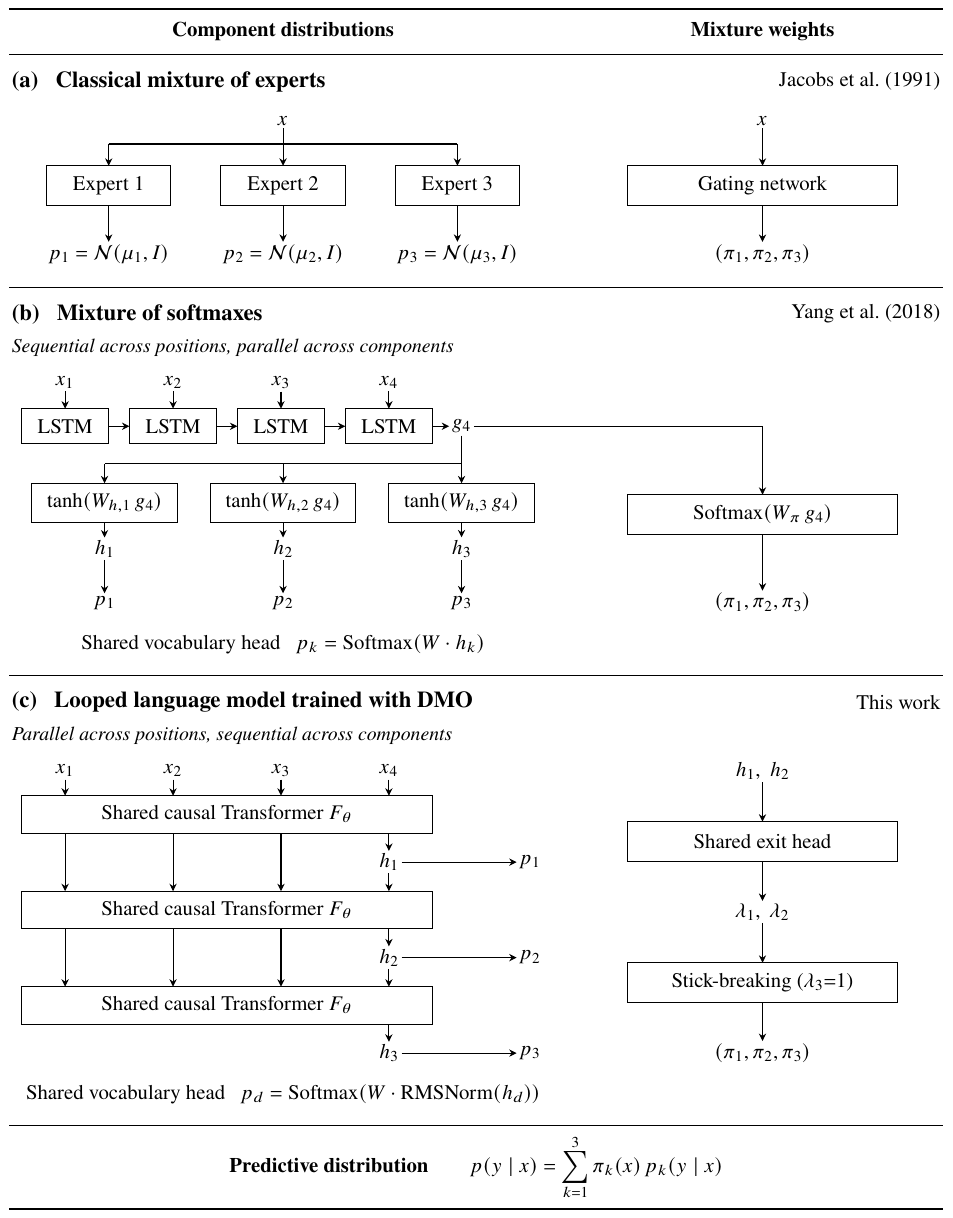}
\caption{\textbf{How classical MoE, MoS, and looped language models construct their predictive distributions.} We show three components per model. (a) \citet{jacobs1991adaptive} use separate experts to predict Gaussian means and a gate to assign mixture weights. Panels (b) and (c) illustrate how LSTM-based MoS and our Vanilla looped Transformer predict $x_5$ from $x_1,\ldots,x_4$ during teacher-forced training. (b) \citet{yang2018breaking} project the LSTM state $g_4$ into three context vectors in parallel. (c) In the Vanilla looped Transformer, the recurrence itself produces the three vectors $h_d$ at position 4. DMO maximizes the likelihood of the mixture weighted by the exit probabilities.}
\label{fig:mixture-comparison}
\end{minipage}
}]
\end{document}